\ifdefined\pdfminorversion\pdfminorversion=7\relax\fi
\documentclass[10pt,twocolumn,letterpaper]{article}
\usepackage[pagenumbers]{cvpr}
\usepackage{cuted}
\usepackage{mathtools,array,float,needspace,placeins}
\definecolor{linkblue}{rgb}{0.21,0.49,0.74}
\usepackage[breaklinks,colorlinks,allcolors=linkblue]{hyperref}
\newcommand{\method}{{\normalfont\scshape SCORE}}
\newcommand{\KL}{\operatorname{KL}}
\newcommand{\E}{\mathbb{E}}
\newcommand{\R}{\mathbb{R}}
\title{SCORE: Turning Quantization Perturbations into Multimodal Alignment Gains through Dynamic Routing}
\author{%
  Guoqiang Yang\textsuperscript{1,*}\qquad Yuedong Tan\textsuperscript{2,*}\\[3pt]
  {\normalsize \textsuperscript{1}Shanghai Jiao Tong University\qquad
   \textsuperscript{2}University of W\"urzburg}\\[1pt]
  {\small \textsuperscript{*}These authors contributed equally.}%
}
\date{}
\hypersetup{pdftitle={\thetitle},pdfauthor={Guoqiang Yang, Yuedong Tan}}

\begin{document}\maketitle
\setlength{\stripsep}{6pt plus 2pt minus 2pt}
\begin{strip}
\centering\includegraphics[width=\textwidth]{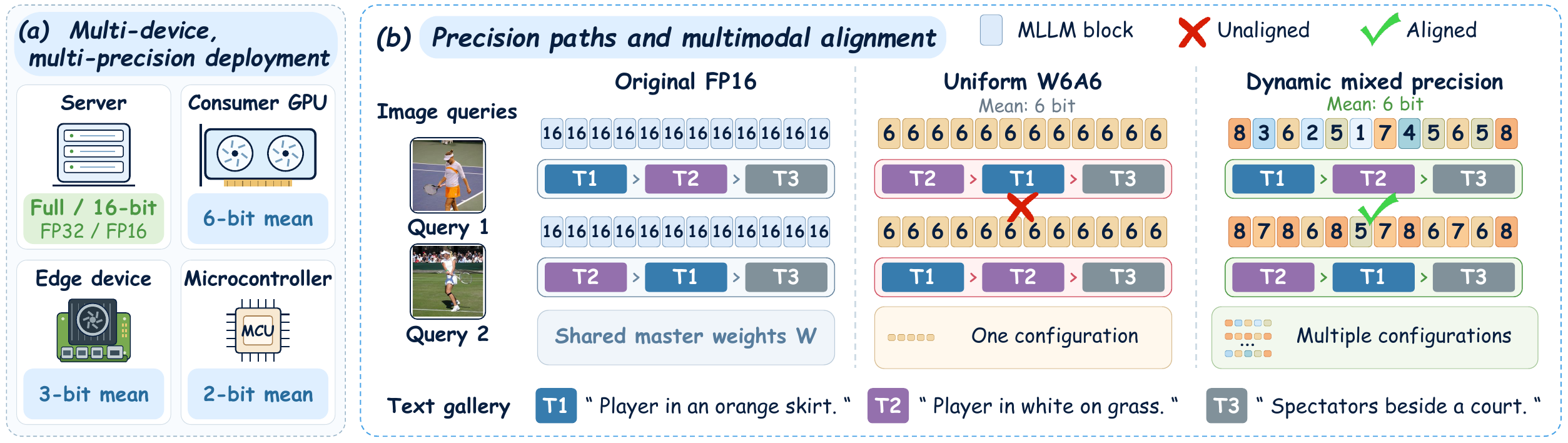}
\captionsetup{hypcap=false}
\captionof{figure}{\textbf{Motivation for dynamic routing in multimodal alignment.}
(a) Computing devices in different application scenarios require different precision budgets.
(b) With shared original weights, uniform quantization applies a single precision configuration to all inputs, and static quantization perturbations may impair multimodal alignment. Dynamic routing supports multiple input-dependent precision configurations, allowing different inputs to follow different precision paths. The resulting dynamic quantization perturbations can instead improve multimodal alignment.}
\label{fig:motivation}
\captionsetup{hypcap=true}
\end{strip}

\begin{abstract}
Multimodal alignment connects vision and language through shared semantic representations, providing a foundation for multimodal retrieval and understanding. Quantization offers an effective approach to deploying multimodal models under different storage and computational constraints. However, existing quantization methods often overlook the accumulation of quantization errors across successive network blocks, which can distort semantic flow trajectories and disrupt cross-modal alignment. Moreover, the semantic flows at the outputs of different blocks vary substantially in their sensitivity to quantization precision, making it difficult for static quantization strategies to exploit this input dependence. To address these challenges, we propose SCORE, a semantic-flow-correction-driven dynamic mixed-precision routing framework that integrates adaptive precision allocation, flow-matching-based blockwise semantic correction, and alignment-risk optimization under precision constraints. Specifically, SCORE dynamically selects blockwise computation paths with different bitwidths for individual queries and introduces bitwidth-conditioned flow matching to correct quantized representations at each block, thereby mitigating the accumulation and propagation of quantization errors through subsequent blocks. Through dynamic routing, SCORE transforms quantization perturbations that would otherwise impair semantic representations into input-adaptive computational flexibility, creating richer semantic trajectories under shared weights and unlocking the representational potential of low-precision models to enhance cross-modal semantic expressiveness. Extensive experiments demonstrate that SCORE consistently achieves superior or highly competitive image–text retrieval performance across diverse vision-language models and a wide range of 2–7-bit quantization settings, demonstrating its effectiveness in preserving cross-modal semantic alignment across diverse architectures and precision budgets.
\end{abstract}

\section{Introduction}
\label{sec:introduction}
Multimodal alignment gives images and language a shared semantic reference. CLIP and SigLIP learn compatible embeddings for corresponding visual and textual content~\cite{clip,siglip}, supporting cross-modal matching and multimodal understanding. As vision--language models (VLMs) become increasingly capable of multimodal understanding, demand for their deployment across diverse applications continues to grow. As shown in Fig.~\ref{fig:motivation}(a), hardware platforms such as servers, consumer GPUs, edge devices and microcontrollers impose different storage and computational constraints. Quantization offers an effective way to accommodate these resource budgets by adjusting a model's numerical precision. This raises a central question: how can a single pretrained multimodal backbone preserve cross-modal alignment across different precision budgets?

As illustrated in Fig.~\ref{fig:motivation}(b), semantic information in VLMs propagates through successive encoder blocks. Conventional uniform-precision quantization applies a single weight-precision configuration to all inputs, limiting the flexibility of the quantized computation. Quantization introduces semantic information loss that can impair cross-modal alignment, while a fixed configuration provides no mechanism for adapting precision to individual queries. Allowing different queries to use different precision configurations expands the range of input-dependent computation paths available to the model. This flexibility allows precision allocation to adapt to each query's semantic requirements, helping reduce semantic information loss and improve cross-modal alignment.

We conceptualize multimodal alignment in VLMs as a process that develops progressively across network depth. As an input passes through successive blocks, its hidden states evolve along a semantic trajectory toward the shared embedding space. Quantization perturbs this trajectory, and each block passes its perturbed output to the next. Local quantization errors therefore propagate through successive states and can ultimately alter the semantic correspondence between images and text. However, their impact on alignment depends on the query and the block. Some perturbations preserve existing matches, whereas others can divert the semantic trajectory from the correct matching target. Precision allocation therefore requires identifying perturbations that affect cross-modal matching for the current input and using the limited bit budget to protect these critical computations. Building on this insight, we combine dynamic precision routing with semantic correction. Query-dependent blockwise precision configurations expand the computation paths available under shared weights. Semantic correction repairs the states passed between blocks, mitigating the accumulation and propagation of quantization errors. The router then allocates precision according to the alignment risk remaining after correction. This directs the limited budget toward semantic deviations that correction has not resolved, preserving cross-modal alignment throughout the trajectory. Our core idea is to use dynamic routing to transform quantization perturbations that would otherwise impair model expressiveness into input-adaptive computational diversity, thereby enhancing semantic expressiveness.

We introduce SCORE, which combines dynamic precision routing with semantic flow correction for efficient VLM quantization in multimodal alignment, without requiring full-model fine-tuning. Figure~\ref{fig:framework}(a) illustrates the SCORE architecture. Given a user-specified average precision budget, a lightweight router dynamically assigns precision to each block by balancing alignment risk and bit cost. Each block executes at its assigned precision, followed by flow-matching-based correction of its semantic representation. More specifically, as shown in Fig.~\ref{fig:framework}(b), the router evaluates candidate precision paths according to their predicted alignment risks and bit costs, subject to budget-feasibility constraints. Figure~\ref{fig:framework}(c) details the correction process. A bitwidth-conditioned vector field learns to transport quantized states toward same-modality teacher states. Two integration steps then write each corrected state back into the semantic trajectory. Endpoint and cross-modal objectives connect these local corrections to the shared embedding space.

We assess alignment through bidirectional image--text retrieval against fixed original-precision galleries. Across multiple VLM settings, SCORE achieves the highest mR at all 24 model--budget operating points. Dynamic routing improves two-bit mR over static FM by 0.56--5.54 points. At four bits, CLIP B/16 reaches 68.73 mR, compared with 7.75 for direct quantization and 59.85 for RepQ-ViT plus QwT. Precision distributions show how dynamic routing allocates the bit budget across blocks and modalities, while attribution maps illustrate how quantization and semantic correction affect spatial responses associated with image--text matching.

Our contributions are:
\begin{itemize}
    \item \textbf{A dynamic quantization framework for multimodal alignment.}
    We introduce SCORE, which expands the computation paths available under shared weights through input-adaptive blockwise precision configurations.
    It preserves multimodal alignment across different precision budgets without requiring full backbone fine-tuning.

    \item \textbf{Coupled semantic flow correction and alignment-aware routing.}
    A bitwidth-conditioned vector field repairs block outputs through two integration steps, while routing allocates precision according to the alignment risk remaining after correction.
    Together, these mechanisms suppress the accumulation and propagation of quantization errors along semantic trajectories while strictly satisfying the average bitwidth budget.

    \item \textbf{Systematic evaluation across models and precision budgets.}
    Across multiple VLMs and 2--7-bit budgets, SCORE achieves the highest mR among the compared methods at all evaluated model--budget operating points.
    Executed precision distributions and caption-conditioned attribution maps further clarify the roles of semantic correction and dynamic routing in recovering cross-modal matches.
\end{itemize}

\section{Related Work}
\paragraph{Multimodal alignment.}
CLIP learns shared image--text representations from natural-language supervision~\cite{clip}, while SigLIP introduces a pairwise sigmoid objective~\cite{siglip}. SigLIP 2 extends the representation-learning recipe~\cite{siglip2}. GME and Qwen3-VL-Embedding build retrieval interfaces on multimodal language-model backbones~\cite{gme,qwen3vlembedding}. TinyCLIP compresses vision--language models through affinity mimicking and weight inheritance~\cite{tinyclip}. We retain the pretrained encoders as the semantic reference and train small modules to preserve their cross-modal compatibility under quantization.

\paragraph{Quantization and compensation.}
AdaRound learns data-dependent rounding decisions~\cite{adaround}. RepQ-ViT uses scale reparameterization to handle activation distributions in vision Transformers~\cite{repq}. QwT fits blockwise linear compensation to recover information from quantized representations~\cite{qwt}. P4Q combines quantization with prompts, adapters and teacher-similarity supervision~\cite{p4q}. These methods provide numerical and semantic compensation mechanisms. Our method learns a nonlinear, bit-conditioned transport whose corrected outputs continue through the network, and couples this transport to precision selection through cross-modal alignment risk.

\paragraph{Dynamic precision and flow matching.}
HAQ allocates mixed precision with hardware-aware feedback~\cite{haq}; instance-aware quantization conditions precision on the input~\cite{dqnet}; Bit-Mixer supports runtime bitwidth selection with shared network weights~\cite{bitmixer}. Flow matching trains vector fields from conditional-path velocities~\cite{fm}, including extensions to geometric spaces~\cite{rfm}. \method\ connects flow correction and dynamic precision through the alignment of the corrected representation. Its controller learns how candidate computations preserve cross-modal relations after correction. Image--text ranking supplies a concrete alignment-risk signal for the evaluated implementation, under a prescribed bit budget.

\section{Method}
\label{sec:method}
\begin{figure*}[t]
    \centering
    \includegraphics[width=\textwidth]{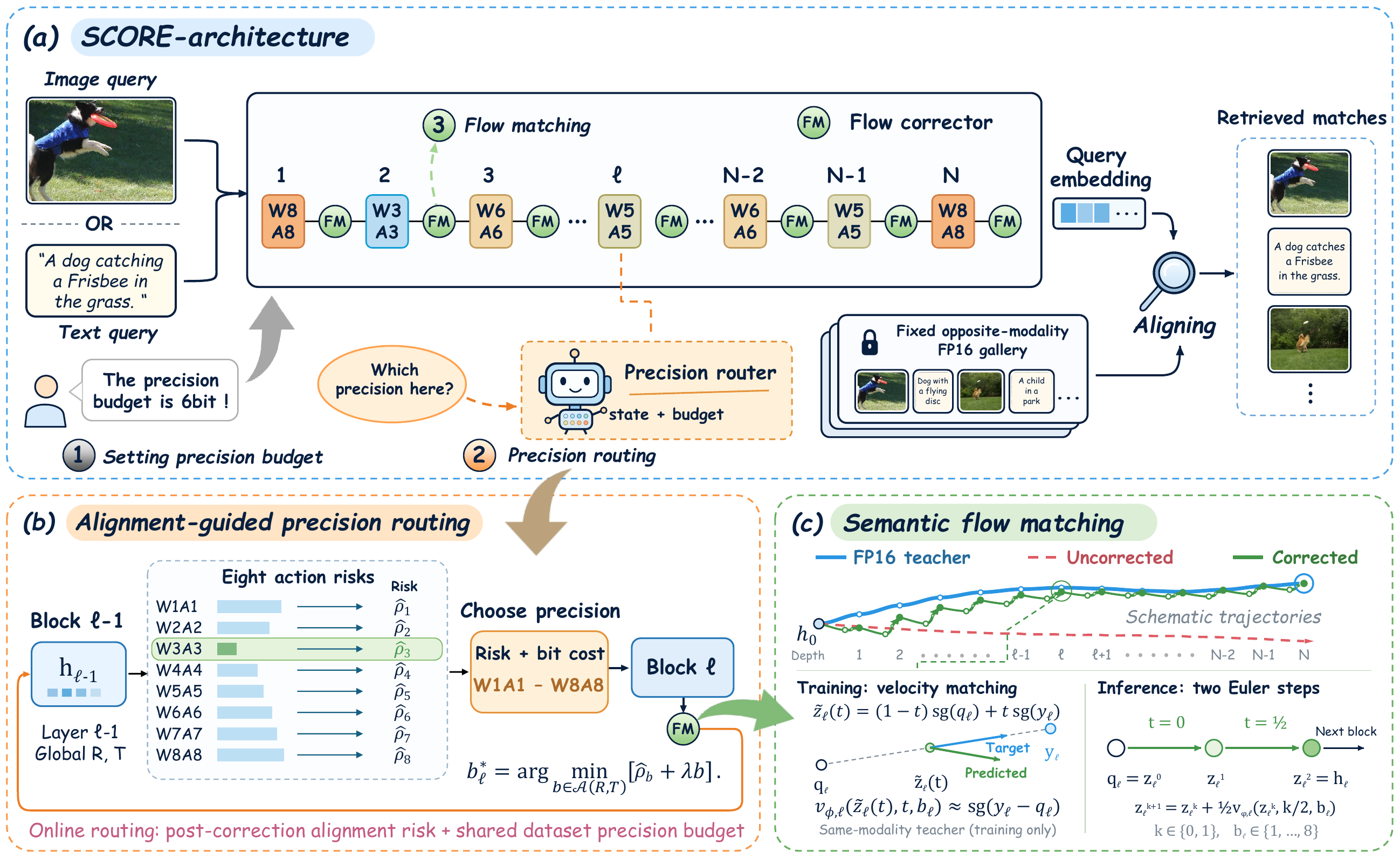}
    \caption{\textbf{Implementation of SCORE.}
(a) Given an average precision budget $B$, SCORE alternates quantized encoder blocks with semantic flow correctors.
The query embedding searches a fixed opposite-modality gallery.
    (b) The router selects blockwise precision by balancing predicted post-correction alignment risk and bit cost while satisfying the budget constraint.
    (c) A bitwidth-conditioned vector field is trained using same-modality teacher states.
    At inference, two Euler steps produce the corrected state for the next block.
Here $\operatorname{sg}$ denotes stop-gradient.
The trajectories and risk bars are schematic illustrations of the mechanism.}
    \label{fig:framework}
\end{figure*}

\subsection{Alignment through Semantic Trajectories}
Let $f_{\mathrm I}$ and $f_{\mathrm T}$ map image and text inputs into a shared space of normalized embeddings. Their cross-modal relation is measured by
\begin{equation}
s(x_{\mathrm I},x_{\mathrm T})=f_{\mathrm I}(x_{\mathrm I})^\top f_{\mathrm T}(x_{\mathrm T}).
\label{eq:alignment-similarity}
\end{equation}
Figure~\ref{fig:framework}(a) follows the similarity in Eq.~\ref{eq:alignment-similarity} from a query $x$ to its gallery matches. The query uses its quantized, corrected encoder; opposite-modality gallery embeddings remain fixed at original precision. The user's budget $B$ controls computation along this trajectory. We write $L_m$ for the number of blocks in modality $m\in\{\mathrm I,\mathrm T\}$, corresponding to depth $N$ in the diagram.

Each of the $L_m$ encoder blocks has frozen master weights $W_{m,\ell}$. Quantized views $Q_b(W_{m,\ell})$, $b\in\{1,\ldots,8\}$, share these weights. Covered activation operands use the same selected bitwidth, giving paired W$b$A$b$ computation. The path $\mathbf b_m(x)=(b_1,\ldots,b_{L_m})$ forms sequentially as the router selects each block's precision from its current input state. Before budget constraints, the shared parameterization admits $8^{L_m}$ precision configurations.

Let $h_0$ be the encoder entry state and $h_{\ell-1}$ the corrected state entering block $\ell$. Its quantized output and corrected continuation are
\begin{equation}
q_\ell=F_{m,\ell,b_\ell}(h_{\ell-1}),\qquad
h_\ell=\operatorname{Flow}_{\phi,m,\ell}(q_\ell,b_\ell).
\label{eq:block-chain}
\end{equation}
Equation~\ref{eq:block-chain} is the block--FM pair in Fig.~\ref{fig:framework}(a): the colored rectangle computes $q_\ell$, the green FM node produces $h_\ell$, and the next rectangle consumes that corrected state. All blocks remain present. Correction operates in each tower's native hidden coordinates; cross-modal objectives couple their final embeddings.

\subsection{Bitwidth-Conditioned Flow Correction}
Figure~\ref{fig:framework}(c) separates the teacher trajectory (blue), accumulated quantization drift (red), and corrected continuation (green). For each block, the original-precision encoder supplies a same-query, same-modality target $y_\ell$. A vector field with bottleneck width $r$ learns the transport from $q_\ell$ toward this reference,
\begin{equation}
\begin{split}
v_{\phi,m,\ell}(z,t,b)
&=U_{m,\ell}\operatorname{SiLU}\bigl(D_{m,\ell}z\\
&\quad+e_{m,\ell}(b)+T_{m,\ell}[t,1]^\top\bigr),
\end{split}
\label{eq:field}
\end{equation}
where $D_{m,\ell}\in\R^{r\times d_{m,\ell}}$, $U_{m,\ell}\in\R^{d_{m,\ell}\times r}$, $e_{m,\ell}(b)\in\R^r$ and $T_{m,\ell}\in\R^{r\times2}$ for hidden width $d_{m,\ell}$. Equation~\ref{eq:field} applies to each token, with bitwidth and time conditions shared across tokens. One field serves all bitwidths and both integration steps within a block. The inference branch of Fig.~\ref{fig:framework}(c) executes
\begin{equation}
\begin{aligned}
z_\ell^0&=q_\ell,\\
z_\ell^{k+1}&=z_\ell^k+\tfrac12v_{\phi,m,\ell}(z_\ell^k,k/2,b_\ell),\quad k=0,1,\\
h_\ell&=z_\ell^2.
\end{aligned}
\label{eq:correction}
\end{equation}
Equation~\ref{eq:correction} uses two explicit Euler steps of size $\tfrac12$, evaluating the field at $t=0$ and $t=\tfrac12$ to reach $t=1$. Its endpoint $h_\ell$ continues through Eq.~\ref{eq:block-chain}. Teacher states are required only for training.

\paragraph{Learning the transport.}
The training branch of Fig.~\ref{fig:framework}(c) follows conditional flow matching~\cite{fm}. Define detached endpoints $\bar q_\ell=\operatorname{sg}(q_\ell)$ and $\bar y_\ell=\operatorname{sg}(y_\ell)$, where $\operatorname{sg}$ stops gradients. Their interpolation is $\widetilde z_\ell(t)=(1-t)\bar q_\ell+t\bar y_\ell$, with target velocity $\partial_t\widetilde z_\ell=\bar y_\ell-\bar q_\ell$. For $t\sim\mathcal U[0,1]$, the auxiliary objective is
\begin{equation}
\mathcal L_{\mathrm{FM}}=
\E_{m,x,\ell,t}\frac{\mathcal E_\ell\!\left(v_{\phi,m,\ell}(\widetilde z_\ell(t),t,b_\ell)-(\bar y_\ell-\bar q_\ell)\right)}
{\max\!\left(\mathcal E_\ell(\bar y_\ell),\epsilon_{\mathrm{FM}}\right)}.
\label{eq:fm}
\end{equation}
Here $\mathcal E_\ell(a)$ averages squared entries over valid tokens and hidden channels, excluding padding, and $\epsilon_{\mathrm{FM}}>0$ stabilizes normalization. Equation~\ref{eq:fm} regresses the green velocity arrow onto the detached blue displacement in Fig.~\ref{fig:framework}(c), under the active precision policy. Main-objective gradients pass through the rollout and frozen backbone to preceding correctors.

\paragraph{Connecting local repair to cross-modal alignment.}
The main objective couples multi-positive cross-modal matching, teacher relation distillation and corrected-state endpoint alignment. Continuation additionally anchors embeddings to the starting corrected model,
\begin{equation}
\mathcal L_{\mathrm{main}}=\mathcal L_{\mathrm{ret}}+\mathcal L_{\mathrm{rel}}
+\mathcal L_{\mathrm{end}}+\gamma\mathcal L_{\mathrm{cons}}.
\label{eq:main-loss}
\end{equation}
In Eq.~\ref{eq:main-loss}, $\gamma=0$ during initial training and $\gamma>0$ during continuation. Let $P_x$ and $\bar P_x$ be student and teacher softmax distributions at temperature $\tau_d>0$ over a shared gallery subset. This subset contains all positives $\mathcal G^+(x)$ and teacher-selected hard negatives. Then $\mathcal L_{\mathrm{ret}}=-\E_x\log\sum_{a\in\mathcal G^+(x)}P_x(a)$ and $\mathcal L_{\mathrm{rel}}=\E_x\KL(\bar P_x\|P_x)$. All captions of the same image are positives. The endpoint term averages $\mathcal E_\ell(h_\ell-y_\ell)/\max(\mathcal E_\ell(y_\ell),\epsilon_{\mathrm{FM}})$ over blocks and queries. Consistency minimizes one minus cosine similarity to the detached starting corrected embedding. Both modalities contribute to these losses.

For corrector parameters $\phi$, define $g_{\mathrm M}=\nabla_\phi\mathcal L_{\mathrm{main}}$ and $g_{\mathrm F}=\alpha_{\mathrm{FM}}\nabla_\phi\mathcal L_{\mathrm{FM}}$, with auxiliary weight $\alpha_{\mathrm{FM}}>0$. Their combined gradient is
\begin{equation}
g=g_{\mathrm M}+g_{\mathrm F}
-\frac{\min(0,\langle g_{\mathrm F},g_{\mathrm M}\rangle)}
{\max(\|g_{\mathrm M}\|^2,\epsilon_g)}g_{\mathrm M}.
\label{eq:projection}
\end{equation}
Equation~\ref{eq:projection} reduces conflicting auxiliary gradients, with $\epsilon_g>0$ stabilizing the denominator. When $\|g_{\mathrm M}\|^2\ge\epsilon_g$, a conflicting auxiliary component becomes orthogonal to $g_{\mathrm M}$. The residual control uses the identical field and rollout, trained with Eq.~\ref{eq:main-loss}. The all-block corrector has 247,680 parameters for either CLIP backbone and 296,832 for either SigLIP resolution at $r=8$.

\subsection{Alignment Risk under an Exact Budget}
The budget-setting operation in Fig.~\ref{fig:framework}(a) specifies a mean block precision $B$. Across $N_m$ queries, the precision account satisfies
\begin{equation}
\sum_{i=1}^{N_m}\sum_{\ell=1}^{L_m}b_{i,\ell}=N_mL_mB.
\label{eq:budget}
\end{equation}
Equation~\ref{eq:budget} applies separately to image and text directions, with $1\le B\le8$ and integer $N_mL_mB$. It constrains the arithmetic mean over covered Transformer blocks; W8A8 entry and readout boundaries are accounted for separately. Individual queries can receive different totals under the shared account.

The eight risk bars in Fig.~\ref{fig:framework}(b) score candidate bitwidths using their relative post-correction alignment risks. Calibration evaluates each candidate block, its correction and the remaining blocks against a fixed gallery. Let $s^+$ be the best positive similarity and $s_k^-$ the $k$th-largest negative similarity. The ranking-risk surrogate is
\begin{equation}
\rho=\frac13\sum_{k\in\{1,5,10\}}\sigma((s_k^--s^+)/\tau_\rho).
\label{eq:rank-risk}
\end{equation}
Here $\sigma$ is the sigmoid function and $\tau_\rho>0$ its temperature. Equation~\ref{eq:rank-risk} increases when negatives outrank the best positive. Counterfactual branches and teacher states supply calibration supervision; online routing uses the available corrected state.

In Fig.~\ref{fig:framework}(b), $h_{\ell-1}$ is the corrected prefix and ``Global $R,T$'' is the remaining budget account. Index sequential decisions by $j$, reserving $t$ for integration time. Initialize $R_0=N_mL_mB$ and $T_0=N_mL_m$. With remaining bits $R_j$ and decisions $T_j$, feasible actions are
\begin{equation}
\mathcal A_j=\{b\in\{1,\ldots,8\}:T_j-1\leq R_j-b\leq8(T_j-1)\}.
\label{eq:feasible}
\end{equation}
The diagram's ``Risk + bit cost'' selection is
\begin{equation}
b_j=\arg\min_{b\in\mathcal A_j}[\widehat\rho_\theta(\xi_j)_b+\lambda_j b],
\label{eq:routing}
\end{equation}
where $\xi_j$ summarizes the corrected prefix, layer, previous bitwidth and budget context. In Eq.~\ref{eq:routing}, the price is $\lambda_j=\lambda_0+\kappa(S_j-Bn_j)/\max(L_m,n_j)$, with calibrated base price $\lambda_0$ and feedback gain $\kappa\ge0$. Here $n_j=T_0-T_j$ counts completed decisions and $S_j=R_0-R_j$ counts spent bits. Overspending increases the price of high precision.

After the selected block and correction, the orange loop carries the new state forward and updates $(R_{j+1},T_{j+1})=(R_j-b_j,T_j-1)$. Equation~\ref{eq:feasible} preserves $T_j\le R_j\le8T_j$; at $T_j=1$, it forces $b_j=R_j$. The final account therefore satisfies $R=0$, establishing Eq.~\ref{eq:budget} while allowing the five-/seven-bit query allocation in Fig.~\ref{fig:motivation}(b). A per-query quota additionally applies Eq.~\ref{eq:feasible} to a query-local account and intersects the two feasible sets, requiring integer $L_mB$.

\subsection{Learning Blockwise Precision Routing}
\label{sec:router-training}
The router learns from corrected outcomes of individual block decisions. At each calibration prefix, a candidate bitwidth is executed and the remaining blocks follow the current continuation policy. Branches share the same prefix and random draws, while maintaining their own feasible budget accounts. Let $\rho_j(b)$ be the resulting risk from Eq.~\ref{eq:rank-risk}, and let $\bar\rho_j=|\mathcal A_j|^{-1}\sum_{a\in\mathcal A_j}\rho_j(a)$. Over valid calibration state--action pairs $\mathcal C$, training minimizes
\begin{equation}
\mathcal L_{\mathrm{route}}=\frac1{|\mathcal C|}\sum_{(j,b)\in\mathcal C}
\left[\widehat\rho_\theta(\xi_j)_b-(\rho_j(b)-\bar\rho_j)\right]^2.
\label{eq:router-loss}
\end{equation}
Centering in Eq.~\ref{eq:router-loss} preserves action ordering and the risk-plus-cost decision, because the subtracted value is shared by all actions at a prefix. A lightweight MLP predicts the eight relative risks from pooled state statistics and routing context. During inference, Eq.~\ref{eq:routing} selects the current bitwidth, Eq.~\ref{eq:block-chain} produces the corrected continuation, and the next decision uses that updated state. The complete precision path emerges from these successive block decisions.

\begin{table*}[t]
\centering\small\setlength{\tabcolsep}{3.0pt}
\caption{Retrieval mR (\%) on Flickr30k validation with CLIP B/32 and B/16. Bold marks the best results.}
\label{tab:clip-main}
\begin{tabular}{@{}lrrrrrrrrrrrr@{}}\toprule
& \multicolumn{6}{c}{CLIP ViT-B/32 (FP16: 85.120)} & \multicolumn{6}{c}{CLIP ViT-B/16 (FP16: 86.873)} \\
\cmidrule(lr){2-7}\cmidrule(l){8-13}
Method & 2 bit & 3 bit & 4 bit & 5 bit & 6 bit & 7 bit & 2 bit & 3 bit & 4 bit & 5 bit & 6 bit & 7 bit \\\midrule
RTN~\cite{quantization_whitepaper} & 0.42 & 0.53 & 5.19 & 72.32 & 83.84 & 84.68 & 0.63 & 0.56 & 7.75 & 80.29 & 86.03 & 86.59 \\
AdaRound~\cite{adaround} & 0.51 & 0.58 & 8.44 & 77.85 & 84.03 & 84.84 & 0.57 & 0.55 & 9.73 & 81.97 & 86.20 & 86.66 \\
RepQ-ViT~\cite{repq} & 0.60 & 1.39 & 12.63 & 59.15 & 71.73 & 77.34 & 0.61 & 1.33 & 20.17 & 51.21 & 71.61 & 76.49 \\
RepQ-ViT + QwT~\cite{repq,qwt} & 0.96 & 9.35 & 32.70 & 77.75 & 82.78 & 83.79 & 0.69 & 11.02 & 59.85 & 80.02 & 84.68 & 85.73 \\
\midrule
Static mixed & 0.87 & 2.59 & 25.35 & 72.47 & 83.41 & 84.92 & 0.88 & 2.76 & 21.33 & 80.29 & 86.17 & 86.64 \\
Static + residual & 1.45 & 16.85 & 39.50 & 81.74 & 86.08 & 86.95 & 3.21 & 19.97 & 42.36 & 86.82 & 89.24 & 89.72 \\
Static + FM & 5.87 & 29.47 & 45.91 & 83.27 & 86.09 & 86.94 & 9.91 & 31.99 & 67.61 & 87.66 & 89.65 & 89.91 \\
Dynamic + residual & 8.06 & 24.69 & 39.90 & 82.57 & 86.05 & 86.71 & 10.47 & 26.37 & 57.39 & 87.72 & 89.46 & 89.77 \\
\textbf{SCORE} & \textbf{8.72} & \textbf{31.27} & \textbf{50.39} & \textbf{83.93} & \textbf{86.62} & \textbf{87.19} & \textbf{15.45} & \textbf{32.84} & \textbf{68.73} & \textbf{88.14} & \textbf{89.68} & \textbf{89.98} \\
\bottomrule\end{tabular}
\end{table*}
\begin{table*}[t]
\centering\small\setlength{\tabcolsep}{3.0pt}
\caption{Retrieval mR (\%) on Flickr30k validation with SigLIP B/16-224 and B/16-256. Bold marks the best results.}
\label{tab:siglip-main}
\begin{tabular}{@{}lrrrrrrrrrrrr@{}}\toprule
& \multicolumn{6}{c}{SigLIP B/16-224 (FP16: 92.373)} & \multicolumn{6}{c}{SigLIP B/16-256 (FP16: 93.060)} \\
\cmidrule(lr){2-7}\cmidrule(l){8-13}
Method & 2 bit & 3 bit & 4 bit & 5 bit & 6 bit & 7 bit & 2 bit & 3 bit & 4 bit & 5 bit & 6 bit & 7 bit \\\midrule
RTN~\cite{quantization_whitepaper} & 0.55 & 1.57 & 22.43 & 84.54 & 89.33 & 90.18 & 0.60 & 1.63 & 25.92 & 88.17 & 90.70 & 91.17 \\
AdaRound~\cite{adaround} & 0.52 & 1.49 & 31.28 & 88.03 & 89.99 & 92.14 & 0.47 & 1.59 & 31.51 & 89.91 & 92.58 & 92.23 \\
RepQ-ViT~\cite{repq} & 0.46 & 1.26 & 37.76 & 84.26 & 81.73 & 91.64 & 0.54 & 1.52 & 48.23 & 86.44 & 86.57 & 92.40 \\
RepQ-ViT + QwT~\cite{repq,qwt} & 0.56 & 8.87 & 71.91 & 88.20 & 90.95 & 92.03 & 0.85 & 10.69 & 78.37 & 89.93 & 91.75 & 92.74 \\
\midrule
Static mixed & 1.75 & 22.55 & 36.57 & 84.90 & 91.13 & 91.54 & 2.59 & 18.32 & 39.74 & 87.96 & 91.46 & 91.97 \\
Static + residual & 3.58 & 37.29 & 73.43 & 89.26 & 91.24 & 91.32 & 13.93 & 39.00 & 80.37 & 90.73 & 92.09 & 92.27 \\
Static + FM & 5.15 & 37.27 & 76.47 & 89.45 & 91.68 & 92.16 & 13.80 & 39.79 & 81.25 & 90.70 & 92.22 & 92.16 \\
Dynamic + residual & 6.78 & 37.46 & 75.19 & 89.61 & 92.05 & 91.98 & 14.04 & 39.30 & 80.74 & 90.86 & 92.76 & 92.72 \\
\textbf{SCORE} & \textbf{7.19} & \textbf{37.73} & \textbf{76.94} & \textbf{89.74} & \textbf{92.13} & \textbf{92.32} & \textbf{14.36} & \textbf{40.28} & \textbf{81.76} & \textbf{90.90} & \textbf{93.15} & \textbf{93.16} \\
\bottomrule\end{tabular}
\end{table*}
\begin{figure*}[t]
\centering\includegraphics[width=\textwidth]{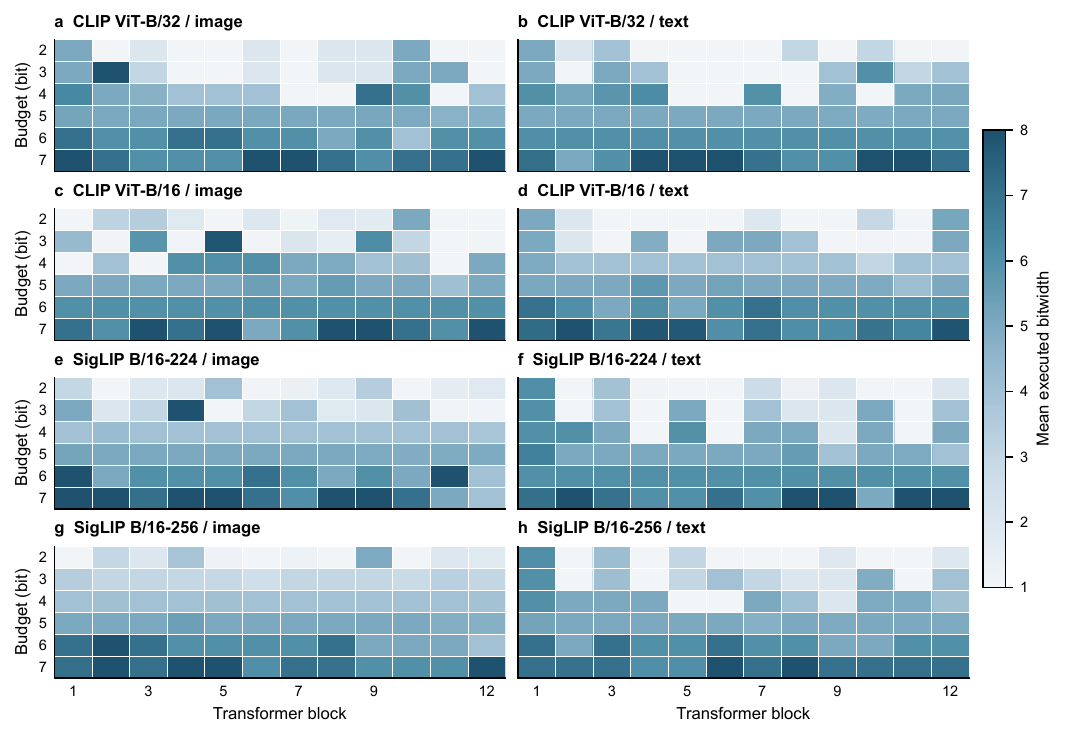}
\caption{\textbf{Executed block precision across six budgets.} Each panel shows the mean selected W/A bitwidth over image or text queries from Flickr30k validation. Rows denote target budgets and columns denote Transformer blocks, with a shared 1--8-bit scale. Every recorded path has a block mean equal to its target. The distributions show how the router allocates each exact budget across depth and modalities.}
\label{fig:budget-precision}
\end{figure*}
\begin{figure*}[t]
\centering\includegraphics[width=\textwidth]{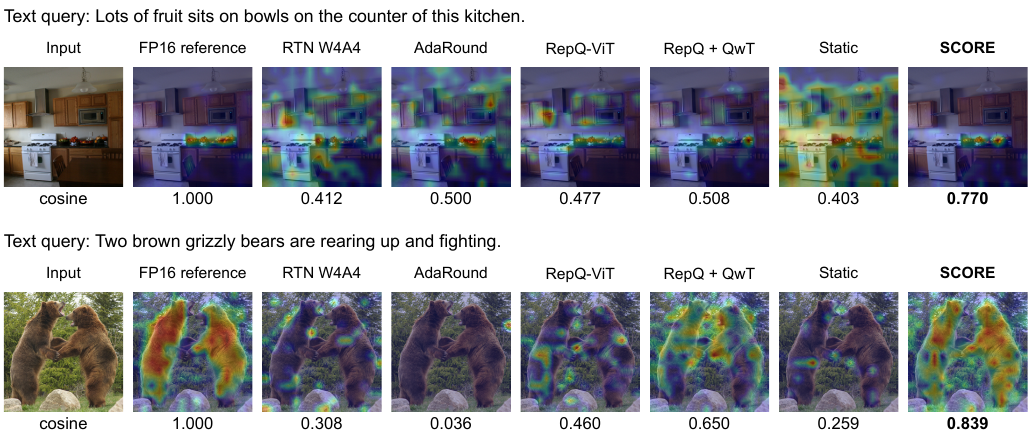}
\caption{\textbf{Selected caption-conditioned attribution at four bits.} Within each row, all methods share the image crop and fixed FP16 caption target. Values are raw-map cosine agreement with FP16; bold marks the best quantized method.}
\label{fig:gradcam-main}
\end{figure*}
\paragraph{Training and selection.}
We first train correction modules on calibration-owner data, then supervise the blockwise router using corrected counterfactual outcomes. Continuation adapts the corrector to the executed routing policy using Eqs.~\ref{eq:main-loss} and~\ref{eq:projection}. Across all models and precision configurations, static and dynamic comparisons use matched starting checkpoints and continuation schedules. A calibration holdout selects checkpoints and routing hyperparameters. The main tables report SCORE; model selection uses calibration data, with evaluation galleries and backbone weights fixed. For SigLIP, we separately select between static and dynamic deployment policies on the calibration holdout.

\section{Experiments}
\label{sec:experiments}
\subsection{Cross-Modal Retrieval Protocol}
We use bidirectional image--text retrieval on Flickr30k~\cite{flickr30k,karpathy} to evaluate cross-modal matching under quantization. Each quantized query searches a fixed opposite-modality gallery from its original-precision model. Holding that gallery fixed anchors the reference semantic space, so the comparison tests how well the query encoder maintains compatibility with it. Mean Recall (mR) averages R@1, R@5 and R@10 in both directions.

\paragraph{Multi-model comparison.}
The principal comparison covers CLIP ViT-B/32, CLIP ViT-B/16 and SigLIP B/16 at input resolutions 224 and 256. Flickr30k validation contains 1,000 images and 5,000 captions. We evaluate six budgets, $B=2,\ldots,7$, with twelve routed blocks per tower and W8A8 entry/readout boundaries. Tables~\ref{tab:clip-main} and~\ref{tab:siglip-main} compare round-to-nearest (RTN)~\cite{quantization_whitepaper}, retrieval adaptations of AdaRound, RepQ-ViT and RepQ-ViT plus QwT, static mixed precision, static and dynamic residual correction, static FM and SCORE. Learned methods use calibration-owner supervision. The backend executes floating-point quantize--dequantize operations; the resource constraint is mean numerical precision over the routed blocks.

\subsection{Cross-Modal Matching at Fixed Budgets}
\paragraph{Preserving matches at low precision.}
SCORE achieves the highest two-bit mR among the compared methods for all four encoders. CLIP B/32 reaches 8.72, compared with 5.87 for static FM, and B/16 reaches 15.45, compared with 9.91. The gains are 2.85 and 5.54 points, respectively. These comparisons use matched continuation training, showing that query-dependent allocation improves matching quality under the same precision budget.

At three and four bits, B/16 SCORE reaches 32.84 and 68.73 mR, exceeding static FM by 0.85 and 1.12 points. At four bits, its gains over RTN and RepQ-ViT plus QwT are 60.98 and 8.88 points, respectively. B/32 reaches 50.39 mR at four bits, compared with 5.19 for RTN and 32.70 for RepQ-ViT plus QwT. Both backbones remain frozen while the correction and routing modules learn to preserve cross-modal compatibility.

\paragraph{Alignment across SigLIP resolutions.}
SCORE improves over static FM at every budget for both SigLIP resolutions. At two bits, mR increases from 5.15 to 7.19 at resolution 224 and from 13.80 to 14.36 at resolution 256. At four bits, SCORE reaches 76.94 and 81.76, exceeding RTN by 54.51 and 55.84 points and static FM by 0.47 and 0.51 points. At six bits, the corresponding scores reach 92.13 and 93.15, with static-FM gains of 0.45 and 0.93 points. The shared correction-and-routing design therefore improves alignment across both spatial token grids.

\paragraph{The alignment--precision trade-off.}
SCORE achieves the highest mR among the compared methods at all 24 model--budget operating points. At five bits, it reaches 83.93/88.14 for CLIP B/32/B/16 and 89.74/90.90 for SigLIP-224/256. At seven bits, these scores increase to 87.19/89.98 and 92.32/93.16, respectively. Dynamic routing improves over static FM throughout the six-budget range. The largest routing gain is 5.54 points for two-bit CLIP B/16, demonstrating the value of input-dependent allocation at this precision. Tables~\ref{tab:clip-main} and~\ref{tab:siglip-main} quantify this alignment--precision relationship for each backbone. Relative to the original FP16 reference, seven-bit CLIP B/16 SCORE improves mR from 86.873 to 89.98 (+3.11 points). This comparison includes task-specific adaptation of the correction and routing modules with the pretrained backbone frozen.

\paragraph{Ablation against a parameter-matched MLP.}
The residual baselines in Tables~\ref{tab:clip-main} and~\ref{tab:siglip-main} use the same bitwidth- and time-conditioned bottleneck MLP as the FM corrector, with bottleneck width $r=8$, identical parameter counts and the same two-step update. Residual correction is trained with $\mathcal L_{\mathrm{main}}$ alone, whereas FM additionally uses $\mathcal L_{\mathrm{FM}}$ with the gradient combination in Eq.~\ref{eq:projection}. Static + residual versus Static + FM and Dynamic + residual versus SCORE thus provide parameter-matched comparisons under static and dynamic routing, respectively. At four bits on CLIP B/16, FM increases mR from 42.36 to 67.61 under static routing and from 57.39 to 68.73 under dynamic routing, gains of 25.25 and 11.34 points. These comparisons support the contribution of flow-matching supervision at fixed correction capacity.

\subsection{Precision along Semantic Trajectories}
\label{sec:allocations}
Figure~\ref{fig:budget-precision} turns the precision-path concept in Fig.~\ref{fig:motivation}(b) into measured allocations: each cell is a block's mean executed bitwidth over all validation queries at the stated budget. The allocation is both depth-dependent and modality-dependent. At four bits, CLIP B/16 image queries allocate approximately six bits to blocks 4--6 while keeping blocks 1, 3 and 11 at one bit; the text tower stays near four bits over most of its depth. The budget therefore protects different parts of the two semantic trajectories.

The action records also show query-dependent path use. CLIP B/16 uses 22 image paths and six text paths at two bits; SigLIP-224 uses 14 and nine. All recorded paths have the exact prescribed sum. The frequencies of all eight bitwidths and the counts of distinct paths show how input adaptation and depth-dependent allocation combine within the same budget.

\paragraph{Caption-conditioned spatial attribution.}
Caption-conditioned Grad-CAM~\cite{gradcam} compares original precision and six quantized methods for four-bit CLIP B/16 and SigLIP B/16-256 using fixed FP16 caption embeddings. Figure~\ref{fig:gradcam-main} shows two examples where SCORE has higher raw-map cosine agreement with FP16 than all five quantized baselines. We examined seven additional examples across three backbones at two-, three- and five-bit budgets.

\Needspace{7\baselineskip}
\section{Conclusion}
\method\ preserves multimodal alignment under precision constraints by coupling semantic flow correction with routing based on corrected alignment outcomes. Two-step, bitwidth-conditioned correction repairs the states passed between encoder blocks, while exact-budget routing adapts precision allocation to each input. Across four CLIP and SigLIP settings, SCORE achieves the highest mR at all 24 evaluated model--budget operating points. Two-bit gains over static FM reach 5.54 points, and four-bit CLIP B/16 and SigLIP-256 reach 68.73 and 81.76 mR. Looking ahead, SCORE provides a foundation for efficient VLM deployment across diverse application scenarios with varying precision budgets and resource constraints.

\FloatBarrier
\raggedbottom

\end{document}